\PassOptionsToPackage{table}{xcolor}
\documentclass{article} 
\usepackage{iclr2027_conference,times}

\usepackage{amsmath,amsfonts,bm}

\def\eqref#1{equation~\ref{#1}}

\def\1{\bm{1}}

\DeclareMathAlphabet{\mathsfit}{\encodingdefault}{\sfdefault}{m}{sl}
\SetMathAlphabet{\mathsfit}{bold}{\encodingdefault}{\sfdefault}{bx}{n}

\usepackage{hyperref}
\usepackage{url}
\usepackage{graphicx}
\usepackage{wrapfig}
\usepackage{dblfloatfix}
\usepackage{placeins}
\usepackage{float}
\usepackage{multirow}
\usepackage{booktabs}
\usepackage[table]{xcolor}
\newcommand{\rankone}[1]{\textbf{#1}}
\newcommand{\ranktwo}[1]{\underline{#1}}
\newcommand{\rankthree}[1]{#1}

\title{GaussTrace: Persistent 3D Trajectories for Dynamic Gaussian Reconstruction from Monocular Video}

\author{Guangli Hu\thanks{Equal contribution.} \\
University of Science and Technology of China\\
Hefei, China \\
\texttt{hgl@mail.ustc.edu.cn} \\
\And
Yayun Xiao\textsuperscript{*} \\
University of Science and Technology of China\\
Hefei, China \\
\texttt{xiaoyayun661@mail.ustc.edu.cn} \\
\And
Youcheng Cai\thanks{Corresponding author.} \\
University of Science and Technology of China\\
Hefei, China \\
\texttt{caiyoucheng@ustc.edu.cn} \\
}

\iclrfinalcopy 

\begin{document}

\maketitle

\begin{figure}[h]
    \centering
    \vspace{-4pt}
    \includegraphics[width=0.98\linewidth]{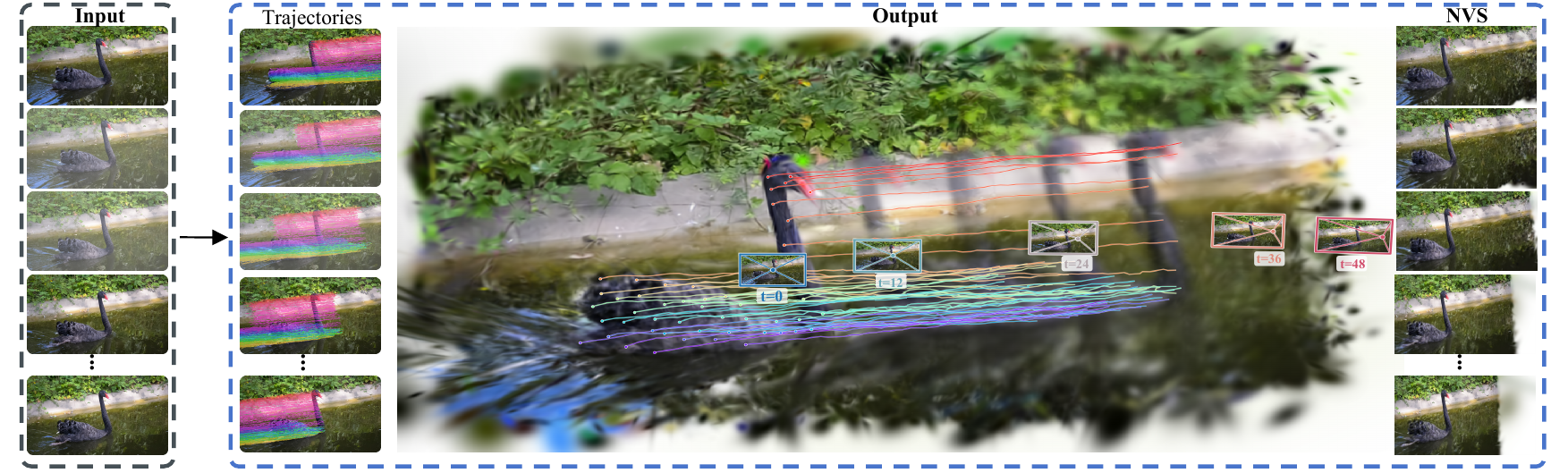}
    \vspace{-4pt}
    \caption{GaussTrace refines persistent 3D trajectories from a single feed-forward prediction, achieving high-quality dynamic Gaussian reconstruction with efficient 2--4 minute optimization.}
    \label{fig:visual-summary}
\end{figure}

\begin{abstract}


Reconstructing dynamic 3D scenes from casually captured monocular video requires temporally coherent motion under sparse, ambiguous observations, yet existing 4D Gaussian Splatting (4DGS) pipelines rely on fragmented preprocessing or expensive scene-specific optimization.
We present \textbf{GaussTrace}, a framework built around persistent 3D trajectories that converts a single feed-forward 4D prediction into unified priors for dynamic Gaussian reconstruction.
\emph{Trajectory-Basis Motion Modeling} (TBMM) groups similar trajectory bases and learns shared translation corrections with local residuals, while \emph{Motion-Aware Routing and Temporal Coreset} (MRTC) combines tri-state motion routing with motion-aware time selection to allocate motion freedom and focus refinement on representative observations.
\emph{Progressive Gaussian Optimization} (PGO) separates scene stabilization from motion refinement before jointly optimizing Gaussian attributes and motion corrections.
Experiments on NVIDIA Dynamic Scenes, iPhone DyCheck, and DAVIS show strong reconstruction quality, sharper dynamic boundaries, and substantially more efficient optimization than representative monocular 4DGS systems.

\end{abstract}

\section{Introduction}

Real-time reconstruction of dynamic 3D scenes from video streams, commonly referred to as 4D reconstruction, is crucial for applications including robotics~\citep{huang2023voxposer,huang2024rekep}, augmented and virtual reality (AR/VR)~\citep{carmigniani2011augmented,cruz1992cave}, and autonomous driving~\citep{sun2020scalability}.
For monocular input, 4D Gaussian Splatting (4DGS) provides a particularly appealing representation by extending explicit 3D Gaussian Splatting (3DGS) primitives~\citep{kerbl20233d} to model time-varying scenes while retaining efficient rasterization and high-quality novel-view synthesis~\citep{yang2024deformable,wu20244d}.
The central challenge, nevertheless, is to enforce temporally consistent motion rather than fit each frame as an independent 3D scene.

Existing monocular 4DGS methods broadly follow two paradigms: per-scene optimization and feed-forward prediction.
Among optimization-based methods, Shape of Motion~\citep{wang2025shape} represents each point trajectory as a linear combination of compact SE(3) motion bases to recover coherent long-range 3D motion.
MoSca~\citep{lei2025mosca} constructs a 4D motion scaffold that compactly encodes scene deformation and anchors Gaussians for joint geometry and appearance reconstruction.
MoDGS~\citep{liu2025modgs} leverages monocular depth priors, 3D-aware initialization, and robust depth supervision to stabilize reconstruction under weak multi-view constraints.
SplineGS~\citep{splinegs2025} models continuous Gaussian trajectories with cubic Hermite splines and adaptively prunes control points according to motion complexity.
Despite these advances, per-scene optimization makes reconstruction slow.
In the feed-forward direction, StreamSplat~\citep{wu2026streamsplat} predicts online dynamic Gaussians from uncalibrated video streams using probabilistic Gaussian sampling, bidirectional deformation, and adaptive Gaussian fusion.
It substantially accelerates reconstruction, but its single-pass prediction generally yields lower reconstruction quality than per-scene optimization.

Recent feed-forward 4D reconstruction models, including D4RT~\citep{zhang2026efficiently}, 4RC~\citep{luo2026rc}, Track4World~\citep{lu2026track4world}, and OmniX~\citep{jiang2026omnix}, directly recover geometry, camera parameters, spatiotemporal correspondences, or dense 3D trajectories from monocular video.
Inspired by these advances, we seek to leverage the coordinate-aligned geometry, camera estimates, dense 3D trajectories, and long-range motion context encoded by feed-forward 4D models as unified priors for dynamic Gaussian reconstruction.
This leads to a central question: \emph{Can we effectively combine feed-forward 4D prediction with per-scene optimization to build an accurate and efficient monocular 4DGS system?}
However, effectively combining the two paradigms raises two key challenges: (1) how to organize corrections to dense feed-forward trajectories through a compact group-shared branch without sacrificing point-wise flexibility; and (2) how to reliably distinguish static and dynamic regions under monocular ambiguity while accounting for uncertain motion, so that each Gaussian receives an appropriate degree of motion freedom.

To address these challenges, we present \textbf{GaussTrace}, a framework built around persistent 3D trajectories that constructs an explicit dynamic Gaussian scene from a single feed-forward 4D prediction.
First, \emph{Trajectory-Basis Motion Modeling} (TBMM) treats the predicted trajectories and trajectory bases as a fixed motion scaffold, groups bases with similar full-sequence motion, and learns a compact group-wise translation-correction branch complemented by point-wise residuals.
Second, \emph{Motion-Aware Routing and Temporal Coreset} (MRTC) combines tri-state motion-confidence routing with motion-aware time selection: a smooth gate assigns static, transitional, or dynamic motion freedom to each Gaussian, while displacement-and-velocity descriptors select representative times for efficient long-sequence refinement.
Third, \emph{Progressive Gaussian Optimization} (PGO) first stabilizes Gaussian coverage, appearance, cameras, and topology, and then fixes topology to jointly refine Gaussian attributes and shared and local trajectory corrections under stage-specific objectives.
Experiments on NVIDIA Dynamic Scenes and iPhone DyCheck~\citep{yoon2020novel,gao2022monocular} show that GaussTrace delivers strong and consistent reconstruction quality across diverse capture settings while requiring only $2$--$4$ minutes of scene-specific optimization.

Our contributions are threefold:
\begin{itemize}
    \item We introduce a monocular 4DGS framework that compiles persistent 3D trajectories predicted by a feed-forward spatiotemporal query model into unified priors for dynamic Gaussian reconstruction.
    \item We propose TBMM and MRTC to preserve long-range trajectory structure, organize learned corrections into group-shared and point-wise paths, assign motion freedom under monocular ambiguity, and concentrate long-video optimization on representative times.
    \item We develop PGO to separate scene stabilization from motion refinement, enabling strong reconstruction quality together with efficient optimization and rendering.
\end{itemize}



\section{Related Work}

\subsection{Dynamic Neural Radiance Fields}

Dynamic NeRF methods extend static NeRF~\citep{mildenhall2021nerf} with scene flow, canonical deformation, time-conditioned radiance, or spatiotemporal factorization; representative examples include D-NeRF, Nerfies, and HyperNeRF~\citep{li2021neural,pumarola2021d,park2021nerfies,park2021hypernerf,wang2021neuraltrajectory,xian2021space}.
For casually captured monocular videos, RoDynRF, MonoNeRF, DynIBaR, MoBluRF, and CTNeRF improve robustness through temporal observations, camera handling, or learned priors~\citep{liu2023robust,tian2023mononerf,li2023dynibar,bui2023MoBluRF,miao2024ctnerf}.
Casual-FVS instead synthesizes casual-video views by warping information from neighboring frames~\citep{lee2023casual-fvs}.
These implicit representations motivate an explicit dynamic representation under monocular ambiguity.

\subsection{Dynamic 3D Gaussian Splatting}

Dynamic Gaussian methods extend 3DGS~\citep{kerbl20233d} through deformation fields, spacetime features, polynomial trajectories, particles, or compact motion factors; 4D Gaussian Splatting (4DGS)~\citep{wu20244d} and Deformable 3D Gaussians~\citep{yang2024deformable} are distinct examples alongside other variants~\citep{liang2023gaufre,li2024spacetime,lin2024gaussian,lee2024fully,kratimenos2023dynmf,huang2024scgs,yang2024real4dgs,duan2024fourdimensional,luiten2024dynamic}.
Dynamic Gaussian Marbles targets robust monocular reconstruction with an explicit Gaussian scene~\citep{stearns2024dynamic}.
Recent monocular systems structure motion with shared 3D bases, scaffolds, depth priors, adaptive spline trajectories, or continuous $\mathrm{SE}(3)$ B-splinegs~\citep{wang2025shape,lei2025mosca,liu2025modgs,splinegs2025,zhang2026continuousmotion}.
Their pipelines commonly combine camera estimation, monocular depth, dynamic masks, optical flow, and long-range 2D tracking.
SpeeDe3DGS further studies efficient dynamic Gaussian modeling through pruning and motion grouping~\citep{speede3dgs2026}.
StreamSplat directly predicts dynamic Gaussians from uncalibrated video streams in an online feed-forward setting~\citep{wu2026streamsplat}.
In contrast, GaussTrace receives mutually aligned depth-ray geometry, dense 3D point trajectories, camera parameters, and trajectory transformation bases from one video model, then restricts optimization to residual corrections supported by the video.

\subsection{Feed-forward Video Reconstruction and Tracking}

Feed-forward geometric models such as DUSt3R, MonST3R, and Align3R directly infer video geometry for dynamic-reconstruction initialization~\citep{dust3r_cvpr24,zhang2024monst3r,lu2025align3r}.
Long-range trackers such as CoTracker provide video correspondences for downstream reconstruction and tracking~\citep{karaev2023cotracker}.
Recent query and world-tracking models, including D4RT, 4RC, Track4World, OmniX, ST4RTrack, SpatialTrackerV2, and 4DGT, predict geometry, cameras, or persistent 3D trajectories directly from video~\citep{zhang2026efficiently,luo2026rc,lu2026track4world,jiang2026omnix,feng2025st4rtrack,xiao2025spatialtrackerv2,xu20254dgt}.
Unlike fully feed-forward renderers, GaussTrace uses OmniX as a unified prior and retains short constrained optimization to adapt canonical Gaussian attributes and correct residual camera--motion errors.


\section{Preliminaries}
\label{sec:preliminaries}

\subsection{3D Gaussian Splatting}

3D Gaussian Splatting (3DGS)~\citep{kerbl20233d} represents a static scene with anisotropic Gaussian primitives $\mathcal G=\{G_i\}_{i=1}^{N}$. Each $G_i$ has center $\mu_i\in\mathbb R^3$, covariance $\Sigma_i=R_iS_iS_i^\top R_i^\top$, opacity $\alpha_i$, and color $c_i$, where $R_i$ and $S_i$ denote rotation and scale.
The spatial influence of $G_i$ at a 3D location $\mathbf x$ is given by
\begin{equation}
 G_i(\mathbf x)=\exp\!\left[-\frac{1}{2}(\mathbf x-\mu_i)^\top
 \Sigma_i^{-1}(\mathbf x-\mu_i)\right].
 \label{eq:gaussian-primitive}
\end{equation}
After projection and depth sorting, alpha compositing yields
\begin{equation}
 \hat C=\sum_{i\in\mathcal N}c_i\widetilde\alpha_i
 \prod_{j<i}\left(1-\widetilde\alpha_j\right),
 \label{eq:prelim-alpha}
\end{equation}
where $\mathcal N$ contains contributing splats and $\widetilde\alpha_i$ combines learned opacity with the projected 2D Gaussian value at the pixel.

\paragraph{Extension to dynamic scenes.}
Static 3DGS shares $\mathcal G$ across observations. Dynamic methods introduce time $t$ and construct
\begin{equation}
 \mathcal G_t=\left\{G_{t,i}=\left(\mu_{t,i},\Sigma_{t,i},\alpha_{t,i},c_{t,i}\right)\right\}_{i=1}^{N},
 \label{eq:dynamic-gaussians}
\end{equation}
by making selected attributes time-dependent, typically through canonical-to-time deformation or explicit trajectories~\citep{luiten2024dynamic,yang2024deformable,wu20244d}. Each $\mathcal G_t$ uses the static-3DGS projection and alpha compositing.

\section{Method}
\subsection{Overview}

\begin{figure*}[t]
    \centering
    \includegraphics[width=1.0\textwidth]{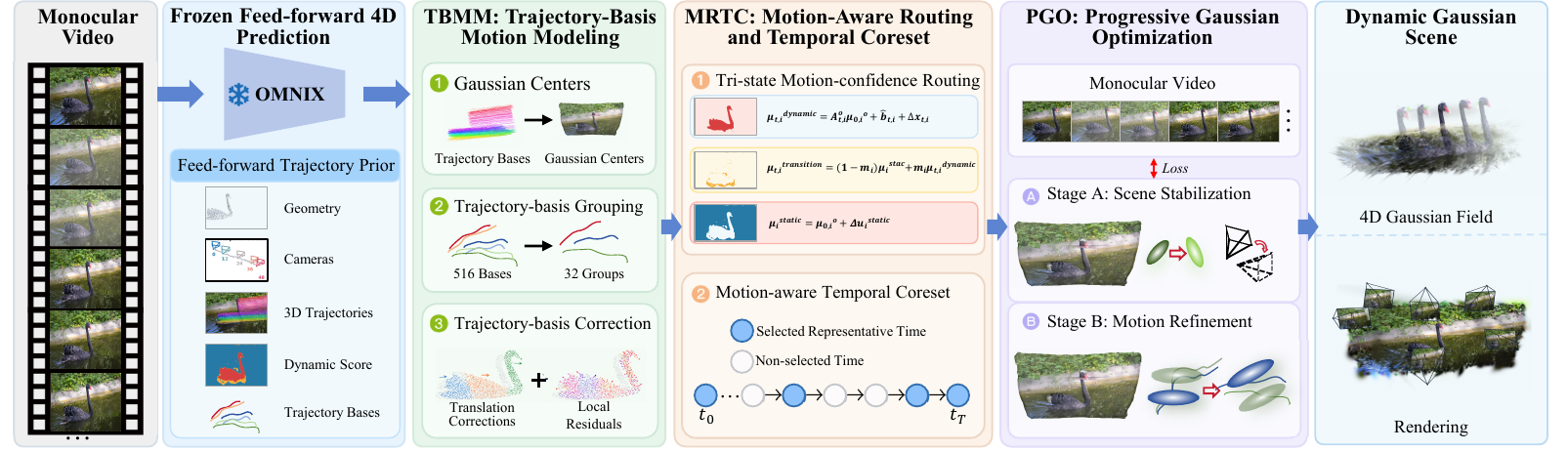}
    \caption{GaussTrace pipeline. Frozen OmniX priors initialize geometry, cameras, trajectories, scores, and bases; PGO first freezes topology, after which TBMM corrects grouped trajectories and MRTC applies tri-state routing and selects representative times for joint refinement.}
    \label{fig:pipeline}
\end{figure*}

Figure~\ref{fig:pipeline} shows GaussTrace, which combines feed-forward 4D priors with per-scene residual optimization for monocular dynamic Gaussian reconstruction. A frozen pass initializes aligned geometry, cameras, trajectories, dynamic scores, and motion bases. PGO first stabilizes Gaussian coverage, appearance, cameras, and topology; after topology is fixed, TBMM groups bases and learns shared translation corrections plus local residuals, while MRTC assigns motion freedom and selects representative times for joint refinement. Together, the modules preserve long-range motion while correcting prediction errors from RGB supervision.

\subsection{Trajectory-Basis Motion Modeling}
\label{sec:representation}

Learning independent time-varying motion for every Gaussian from monocular RGB is underconstrained and inefficient, while an unrefined feed-forward trajectory retains geometric errors. \emph{Trajectory-Basis Motion Modeling} (TBMM) treats the feed-forward trajectory field as a fixed scaffold and organizes its correction into group-shared translations and point-wise residuals. It comprises (1) a \textit{Feed-forward trajectory prior} decoding persistent Gaussian centers from predicted bases; (2) \textit{Trajectory-basis grouping} of bases with similar full-sequence motion; and (3) \textit{Trajectory-basis correction} with shared translations and point-wise residuals.

\paragraph{\normalfont\itshape Feed-forward trajectory prior.}
We choose OmniX~\citep{jiang2026omnix} because its strong 4D-reconstruction and long-range-tracking performance provides reliable motion initialization. One forward pass jointly predicts geometry, cameras, persistent 3D trajectories, dynamic scores, and trajectory bases in a common coordinate system, avoiding heterogeneous-estimator alignment while preserving long-range identities. Given a monocular video $\mathcal I=\{I_t\}_{t=0}^{T-1}$, a frozen pass yields
\begin{equation}
 \left\{C_t^o,\mu^o_{t,i},q_{t,i},S_t,
 \tau^o_{t,k},a_{i,k}\right\}.
 \label{eq:feedforward-priors}
\end{equation}
Here $c=0$ is the canonical source timestamp; $C_t^o=(R_t^o,t_t^o,K_t^o)$, $\mu^o_{t,i}\in\mathbb R^3$, $q_{t,i}\in[0,1]$, and $S_t$ denote camera pose, persistent-point center, confidence, and dynamic-score map. OmniX also provides $K=516$ bases $\tau^o_{t,k}=(r^o_{t,k},b^o_{t,k})\in\mathbb R^6\times\mathbb R^3$ and sparse normalized coefficients $a_{i,k}\in[0,1]$ with $\sum_k a_{i,k}=1$. Taking $\mu^o_{0,i}$ as the reference center, we decode
\begin{equation}
 \tau^o_{t,i}=\sum_{k=1}^{K}a_{i,k}\tau^o_{t,k}
 \longmapsto (A^o_{t,i},b^o_{t,i}),\qquad
 \mu^o_{t,i}=A^o_{t,i}\mu^o_{0,i}+b^o_{t,i}.
 \label{eq:feedforward-motion}
\end{equation}
where the $6$D rotation of $\tau^o_{t,i}$ maps to $A^o_{t,i}\in\mathrm{SO}(3)$ and $b^o_{t,i}\in\mathbb R^3$ is its translation. Feed-forward outputs remain fixed; after topology stabilizes, $a_{i,k}$ is constructed once for the current Gaussian set and vanishes outside point $i$'s sparse basis support.

\paragraph{\normalfont\itshape Trajectory-basis grouping.}
Several of the $516$ bases can encode similar full-sequence motion, making an independent correction for every basis unnecessarily redundant.
We concatenate source-relative rotation-matrix and translation trajectories into a full-sequence descriptor, separately normalized by their global standard deviations over active bases and timestamps.
After Stage-A topology stabilization, the fixed tri-state routing in Section~\ref{sec:tristate-routing} defines the dynamic Gaussian set $\mathcal D$; its basis support weight is $w_k=\sum_{i\in\mathcal D}a_{i,k}$.
We apply one-time deterministic weighted $k$-means~\citep{macqueen1967some} to this descriptor augmented with frozen token semantics, using $w_k$ to produce $G=32$ groups.
We denote the resulting assignment of basis $k$ by $\pi_k\in\{1,\ldots,G\}$.
This grouping uses only frozen outputs and sparse interpolation support; assignments stay fixed and receive no RGB-loss gradients.

\paragraph{\normalfont\itshape Trajectory-basis correction.}
Using these fixed assignments, each group $g$ receives a learnable source-relative translation correction $\Delta\tau_{t,g}\in\mathbb R^3$ at time $t$.
For Gaussian $i$, the fixed weight of group $g$ is $\rho_{i,g}=\sum_{k:\,\pi_k=g}a_{i,k}$, with $\sum_{g=1}^{G}\rho_{i,g}=1$.
Writing the blended prior as $\tau^o_{t,i}=(r^o_{t,i},b^o_{t,i})$, its translation-corrected trajectory transform is
\begin{equation}
 \hat\tau_{t,i}
 =\left(r^o_{t,i},\,
  b^o_{t,i}+\sum_{g=1}^{G}\rho_{i,g}\Delta\tau_{t,g}\right)
  \longmapsto\left(A^o_{t,i},\hat b_{t,i}\right).
 \label{eq:grouped-correction}
\end{equation}
Thus, $\hat\tau_{t,i}$ preserves prior rotation and updates only translation, compressing the group-shared correction branch from $T\times516\times3$ to $T\times32\times3$.
For $N$ active Gaussians, this changes the shared-correction decode and its backward reduction from an $N\times516$ mixture to an $N\times32$ mixture, reducing the computation and coefficient-buffer traffic of this branch by $16.1\times$ while leaving the dense local residual state intact.
To retain per-Gaussian correction freedom, we additionally introduce a point-wise trajectory residual $\Delta x_{t,i}\in\mathbb R^3$.
Applying $\hat\tau_{t,i}$ to the reference center and adding this residual gives the dynamic center
\begin{equation}
 \mu^{\mathrm{dynamic}}_{t,i}
 =A^o_{t,i}\mu^o_{0,i}+\hat b_{t,i}+\Delta x_{t,i}.
 \label{eq:dynamic-center}
\end{equation}
Together, the shared and point-wise paths provide complementary correction capacity: the former ties corrections across Gaussians with common basis support, while the latter retains point-specific adjustments. Thus, grouping makes only the shared correction branch compact; it does not impose a low-dimensional restriction on the final per-Gaussian motion field.

\subsection{Motion-Aware Routing and Temporal Coreset}
\label{sec:tristate-routing}

Monocular motion priors are ambiguous near dynamic boundaries, and long videos contain redundant observations. \emph{Motion-Aware Routing and Temporal Coreset} (MRTC) addresses both by assigning static, transitional, or dynamic motion freedom from point evidence and concentrating updates on representative temporal controls while preserving the full output sequence.

\paragraph{\normalfont\itshape Tri-state motion-confidence routing.}
At its canonical projection $p_{0,i}$, each persistent point receives the fixed score $\theta_i=S_0(p_{0,i})\in[0,1]$.
This forward estimate is a motion prior, not ground truth; RGB supervision refines only the corrections permitted by the fixed routing below.
Because foreground masks are not provided as input, we use this fixed dynamic score to partition Gaussians into static, uncertain, and dynamic states with thresholds $\theta_s=0.10$ and $\theta_d=0.65$.
Following the cubic Hermite smoothstep interpolation for continuous threshold-based blending~\citep{perlin1985image,guenther2011view}, we define the normalized dynamic score and motion gate as
\begin{equation}
 r_i=\operatorname{clamp}\!\left(\frac{\theta_i-\theta_s}{\theta_d-\theta_s},0,1\right),\qquad
 m_i=r_i^2(3-2r_i).
 \label{eq:tristate-gate}
\end{equation}
Here $r_i$ is the score normalized to $[0,1]$ between thresholds, and $m_i$ its smooth motion gate.
Thus $m_i=0$ for static points, $m_i=1$ for dynamic points, and uncertain points receive an intermediate motion gate.

Each Gaussian has time-shared appearance and shape parameters $\boldsymbol{\psi}_i$ and a static displacement $\Delta u_i^{\mathrm{static}}\in\mathbb R^3$.
We explicitly define its static center and its smooth transition between the static and dynamic hypotheses as
\begin{equation}
 \mu^{\mathrm{static}}_i=\mu^o_{0,i}+\Delta u_i^{\mathrm{static}},\qquad
 \mu^{\mathrm{transition}}_{t,i}=(1-m_i)\mu^{\mathrm{static}}_i+m_i\mu^{\mathrm{dynamic}}_{t,i}.
 \label{eq:center-decode}
\end{equation}
The final center $\mu_{t,i}$ is $\mu^{\mathrm{static}}_i$ for $\theta_i\leq\theta_s$, $\mu^{\mathrm{transition}}_{t,i}$ for $\theta_s<\theta_i<\theta_d$, and $\mu^{\mathrm{dynamic}}_{t,i}$ for $\theta_i\geq\theta_d$. Static Gaussians thus remain time-invariant, uncertain ones interpolate between hypotheses, and dynamic ones receive full grouped and point-wise corrections.
Because it uses feed-forward motion scores rather than a binary foreground mask, tri-state routing can retain motion-correction support for uncertain regions, including moving background that a foreground mask may omit.
All three states share one depth-ordering and alpha-compositing pass rather than separate scene models.
We deliberately keep Gaussian covariance time-shared and learn it from all frames rather than transporting it by frozen per-frame basis rotations; this is a fixed-shape approximation that favors a stable shared shape model, not a claim of explicit framewise covariance rotation.

\paragraph{\normalfont\itshape Motion-aware temporal coreset.}
\label{sec:temporal-coreset}
For long videos, sparse temporal support can represent adjacent motion while reaching the calibrated quality criterion with fewer Stage-B updates than full control.
We retain all $T$ outputs but allocate renderer and backward pass only to representative $\mathcal S\subset\{0,\ldots,T-1\}$.
Let $\mathcal U$ denote the eligible dynamic support and $\kappa_0(i)=\arg\max_{1\leq k\leq K}a_{i,k}$ the dominant basis; reindex the $M$ nonempty basis values on $\mathcal U$ as $\kappa(i)\in\{1,\ldots,M\}$, with $\mathcal Q_j=\{i\in\mathcal U\mid\kappa(i)=j\}$.
For each nonempty component, averaging $\mu^o_{t,i}$ over $i\in\mathcal Q_j$ gives prior-trajectory centroid $\mathbf z_{t,j}$, while normalizing $\sum_{i\in\mathcal Q_j}m_i$ across components gives importance $\nu_j$.
We smooth $\mathbf z_{t,j}$ temporally with the fixed binomial kernel $\frac{1}{16}[1,4,6,4,1]$ to obtain $\bar{\mathbf z}_{t,j}$, then compute its source-relative displacement $\mathbf d_{t,j}=\bar{\mathbf z}_{t,j}-\bar{\mathbf z}_{0,j}$ and velocity $\mathbf v_{t,j}=\nabla_t\bar{\mathbf z}_{t,j}$.
Concatenating these component motions and projecting them onto their leading principal directions gives
\begin{equation}
 \mathbf y_t=\operatorname{vec}\!\left(
 \left\{\sqrt{\nu_j}\,\mathbf d_{t,j},\sqrt{\nu_j}\,\mathbf v_{t,j}\right\}_{j:\,\mathcal Q_j\neq\emptyset}\right),\qquad
 \boldsymbol\phi_t=\mathbf V_{d_\phi}^{\mathsf T}(\mathbf y_t-\bar{\mathbf y}).
 \label{eq:coreset-descriptor}
\end{equation}
Here $\bar{\mathbf y}=T^{-1}\sum_{t=0}^{T-1}\mathbf y_t$, and $\mathbf V_{d_\phi}$ contains the leading PCA directions that retain $99.5\%$ of the descriptor variance.
Starting from $\mathcal S=\{0,T-1\}$, we greedily insert the time least explained by neighboring representatives.
For each $t\notin\mathcal S$, let $\ell_t=\max\{s\in\mathcal S\mid s<t\}$ and $u_t=\min\{s\in\mathcal S\mid s>t\}$ denote its nearest selected times.
Using the normalized temporal coordinate $\lambda_t=(t-\ell_t)/(u_t-\ell_t)$, we measure the interpolation error as
\begin{equation}
 e_t=\left\lVert\boldsymbol\phi_t-
 \left[(1-\lambda_t)\boldsymbol\phi_{\ell_t}+\lambda_t\boldsymbol\phi_{u_t}\right]\right\rVert_2.
 \label{eq:coreset-selection}
\end{equation}
We repeatedly add $t^\star=\operatorname*{arg\,max}_{t\notin\mathcal S}e_t$ until $\max_{t\notin\mathcal S}e_t\leq\epsilon$, where $\epsilon=\operatorname{median}_t\lVert\mathbf y_t^{\mathrm{raw}}-\mathbf y_t\rVert_2$ estimates high-frequency trajectory noise by comparing the descriptors before and after temporal smoothing.

\subsection{Progressive Gaussian Optimization}
\label{sec:stages}
\label{sec:objectives}

Early projection and topology errors can distort prematurely refined trajectories. \emph{Progressive Gaussian Optimization} (PGO) separates \textit{Scene stabilization} and \textit{Motion refinement}, releasing residual motion only after Gaussian coverage and camera geometry stabilize.
Input cameras are refined with rotation and translation residuals $(\omega_t,\Delta t_t)$ around $C_t^o$.

\paragraph{\normalfont\itshape Stage A: Scene stabilization.}
Stage A optimizes Gaussian appearance, shape, and cameras with static and trajectory corrections fixed at zero; splitting and pruning occur only here.
The stage objective is
\begin{equation}
 \mathcal L_{\mathrm{A}}=\mathcal L_{\mathrm{rgb}}+\lambda_{\mathrm{shape}}\mathcal L_{\mathrm{shape}}+\lambda_{\mathrm{opacity}}\mathcal L_{\mathrm{opacity}}
 +\lambda_{\mathrm{cam}}\mathcal L_{\mathrm{cam}}+\lambda_{\mathrm{smooth}}\mathcal L_{\mathrm{smooth}}.
 \label{eq:stage-a-objective}
\end{equation}
Here $\mathcal L_{\mathrm{rgb}}=\lambda_{\ell_1}\mathcal L_{\ell_1}+\lambda_{\mathrm{ssim}}\mathcal L_{\mathrm{ssim}}$ supervises rendered RGB with standard $\ell_1$ reconstruction and SSIM~\citep{kerbl20233d,wang2004ssim}; $\lambda_{\ell_1}$ and $\lambda_{\mathrm{ssim}}$ weight the terms and $\mathcal L_{\mathrm{ssim}}$ is differentiable SSIM dissimilarity.
Inspired by Gaussian anisotropy constraints~\citep{xie2024physgaussian}, $\mathcal L_{\mathrm{shape}}$ bounds normal-to-tangential scale ratios to prevent degenerate shapes, while $\mathcal L_{\mathrm{opacity}}$ sparsifies opacity to suppress redundant Gaussians~\citep{kheradmand2024mcmc}.
The camera terms $\mathcal L_{\mathrm{cam}}$ and $\mathcal L_{\mathrm{smooth}}$ penalize residual magnitude and temporal acceleration, respectively:
\begin{equation}
 \mathcal L_{\mathrm{cam}}=\operatorname*{mean}_t\bigl(\lVert\omega_t\rVert_2^2+\lVert\Delta t_t\rVert_2^2\bigr),\qquad
 \mathcal L_{\mathrm{smooth}}=\operatorname*{mean}_{1\leq t<T-1}\bigl(\lVert\nabla_t^2\omega_t\rVert_2^2+\lVert\nabla_t^2\Delta t_t\rVert_2^2\bigr),
 \label{eq:camera-regularization}
\end{equation}
where $\nabla_t^2y_t=y_{t+1}-2y_t+y_{t-1}$.
We then freeze topology, associate each Gaussian with its nearest canonical persistent prior, transfer frozen trajectory, confidence, score, and coefficients, and construct motion gates and basis groups.

\paragraph{\normalfont\itshape Stage B: Motion refinement.}
With fixed topology and, for long videos, a constructed coreset, Stage B jointly refines Gaussian attributes, $\Delta u_i^{\mathrm{static}}$, $\Delta\tau_{t,g}$, $\Delta x_{t,i}$, and cameras by minimizing
\begin{equation}
 \mathcal L_{\mathrm{B}}=\mathcal L_{\mathrm{A}}+\lambda_{\mathrm{reg}}\mathcal L_{\mathrm{reg}}+\lambda_{\mathrm{motion}}\mathcal L_{\mathrm{motion}}.
 \label{eq:stage-b-objective}
\end{equation}
Here $\mathcal L_{\mathrm{A}}$ retains Stage-A reconstruction and regularization; $\mathcal L_{\mathrm{reg}}$ limits correction magnitude by confidence-weighting local residuals, while $\mathcal L_{\mathrm{motion}}$ penalizes local and grouped temporal acceleration:
\begin{equation}
 \begin{aligned}
 \mathcal L_{\mathrm{reg}}&=\frac{1}{TN}\sum_{t,i}\max(q_{t,i},\varepsilon_q)\lVert\Delta x_{t,i}\rVert_1+\eta_{\mathrm{shared}}\frac{1}{TG}\sum_{t,g}\lVert\Delta\tau_{t,g}\rVert_1,\\
 \mathcal L_{\mathrm{motion}}&=\operatorname*{mean}_{t,i}\lVert\nabla_t^2\Delta x_{t,i}\rVert_1+\eta_{\mathrm{shared}}\operatorname*{mean}_{t,g}\lVert\nabla_t^2\Delta\tau_{t,g}\rVert_1,
 \end{aligned}
 \label{eq:motion-regularization}
\end{equation}
where $N$ is the Gaussian count, $\varepsilon_q>0$ floors confidence weights, and $\eta_{\mathrm{shared}}$ balances grouped and local corrections. These penalties favor small, temporally smooth use of both paths, rather than identifying a unique physical shared--local decomposition.

\section{Experiments}


\subsection{Experimental Setup}
\label{sec:implementation}

\paragraph{Implementation details.}
We use Adam with exponential learning-rate decay and the two-stage PGO schedule of Sec.~\ref{sec:stages}.
All quantitative experiments, including every baseline reproduction, use a single NVIDIA RTX 4090 GPU and the same predefined convergence criterion under the corresponding protocol.
Using held-out HyperNeRF validation-rig views, we select the smallest Stage-A/B budget whose further extension fails to improve PSNR by at least $0.005$~dB; full GaussTrace consequently uses fixed $4{,}000$/$3{,}000$ updates on every reported benchmark, while each ablation configuration follows this selection criterion.
For the RGB reconstruction term, we set $\lambda_{\ell_1}=0.8$ and $\lambda_{\mathrm{ssim}}=0.2$ for the $\ell_1$ and SSIM components, respectively. The remaining Stage-A weights are $\lambda_{\mathrm{shape}}=10^{-2}$, $\lambda_{\mathrm{opacity}}=\lambda_{\mathrm{cam}}=10^{-3}$, and $\lambda_{\mathrm{smooth}}=10^{-2}$; the Stage-B weights are $\lambda_{\mathrm{reg}}=\lambda_{\mathrm{motion}}=10^{-4}$. We use $\eta_{\mathrm{shared}}=0.5$ and $\varepsilon_q=10^{-6}$.

\begin{wraptable}[14]{r}{0.49\textwidth}
\caption{Twelve-frame NVIDIA cross-view comparison ($\mathrm{camera}\ 0\!\rightarrow\!1$).}
\label{tab:results}
\centering
\scriptsize
\setlength{\tabcolsep}{1.5pt}
\begin{tabular}{@{}>{\raggedright\arraybackslash}p{0.82in}*{3}{>{\centering\arraybackslash}p{0.38in}}>{\centering\arraybackslash}p{0.56in}@{}}
\toprule
\textbf{Method}
& \textbf{PSNR}$\uparrow$ & \textbf{SSIM}$\uparrow$ & \textbf{LPIPS}$\downarrow$ & \shortstack{\textbf{Training}\\\textbf{Time} $\downarrow$} \\
\midrule
4DGS & 23.76 & 0.748 & 0.113 & \rankthree{9\,min} \\
RoDynRF & 25.50 & 0.782 & 0.069 & 11.2\,h \\
MoSca & \rankthree{26.73} & \rankthree{0.813} & \ranktwo{0.059} & 17\,min \\
Shape of Motion & 23.49 & 0.761 & 0.092 & \rankthree{9\,min} \\
SplineGS & \ranktwo{27.33} & \ranktwo{0.882} & \rankone{0.043} & 1.7\,h \\
$\mathrm{SE}(3)$ B-SplineGS & 20.28 & 0.672 & 0.107 & 20\,min \\
MotionScale & 25.74 & 0.793 & 0.096 & 2\,h \\
StreamSplat & 14.67 & 0.552 & 0.658 & \rankone{10\,s} \\
\textbf{Ours} & \rankone{27.64} & \rankone{0.894} & \rankthree{0.060} & \ranktwo{2\,min} \\
\bottomrule
\end{tabular}
\end{wraptable}

\paragraph{Datasets.}

We evaluate dynamic novel-view synthesis on NVIDIA Dynamic Scenes, iPhone DyCheck, and DAVIS.
NVIDIA Dynamic Scenes~\citep{yoon2020novel} contains seven synchronized multi-camera sequences, enabling fixed-camera cross-view evaluation over short or complete sequences.
iPhone DyCheck~\citep{gao2022monocular} provides casually captured sequences with non-rigid motion and synchronized static views for monocular training and test-view evaluation.
We report PSNR, SSIM~\citep{wang2004ssim}, LPIPS~\citep{zhang2018lpips}, and Training Time, excluding prior extraction and preprocessing for all methods.
DAVIS~\citep{perazzi2016benchmark} provides in-the-wild monocular videos averaging 70 frames but no ground-truth novel views, so we use it for qualitative comparison only.

\paragraph{Baselines.}
We compare against 4D Gaussian Splatting (4DGS)~\citep{wu20244d}, RoDynRF~\citep{liu2023robust}, MoSca~\citep{lei2025mosca}, Shape of Motion~\citep{wang2025shape}, SplineGS~\citep{splinegs2025}, $\mathrm{SE}(3)$ B-SplineGS~\citep{zhang2026continuousmotion}, MotionScale~\citep{zhou2026motionscale}, Gaussian Flow~\citep{lin2024gaussian}, Gaussian Marbles~\citep{stearns2024dynamic}, and StreamSplat~\citep{wu2026streamsplat}.
Every quantitative baseline entry is reproduced by us from its publicly released implementation using the protocol-specific split and the common convergence criterion above.

\begin{figure*}[!t]
    \centering
    \includegraphics[width=0.92\textwidth]{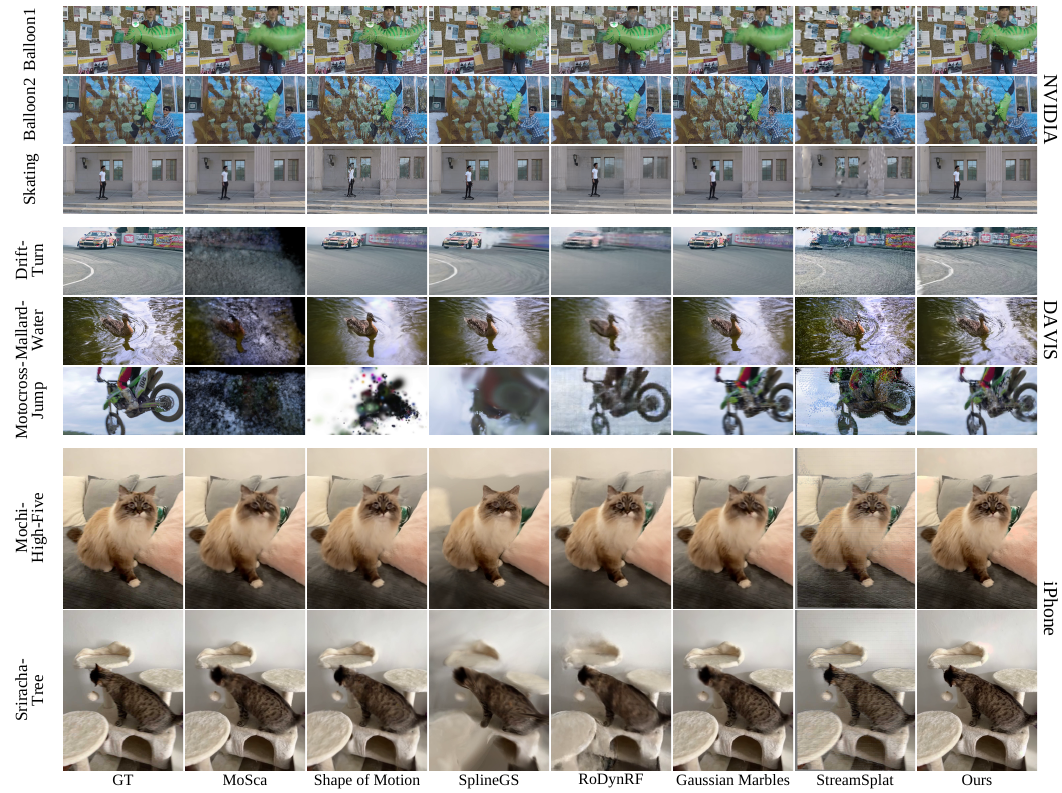}
    \caption{Qualitative comparison on NVIDIA Dynamic Scenes, DAVIS, and iPhone. GaussTrace yields sharper object boundaries, more coherent motion, and more faithful dynamic details than competing methods.}
    \label{fig:dynamic-example}
\end{figure*}

\subsection{Comparisons}

\paragraph{NVIDIA Dynamic Scenes.}
For the 12-frame cross-view evaluation, we train on camera~0 at $t=0,\ldots,11$ and evaluate synchronized camera~1 frames.
Table~\ref{tab:results} reports best PSNR/SSIM, third-lowest LPIPS, and second-fastest optimization; Figure~\ref{fig:dynamic-example} shows sharper boundaries, more accurate motion, and more faithful dynamic details.

For the complete-sequence cross-view evaluation, camera~0 supplies the monocular sequence and synchronous camera~1 defines NVS evaluation.
Table~\ref{tab:iphone-mean} reports best PSNR/SSIM and optimizer time under both fixed-camera protocols, with second-lowest LPIPS; consistency across sparse-frame and full-sequence protocols shows that the trajectory prior remains effective under limited and dense temporal coverage.

\paragraph{iPhone DyCheck.}
On iPhone DyCheck~\citep{gao2022monocular}, we reconstruct the released monocular training videos and evaluate the released held-out static views; GaussTrace attains best PSNR/SSIM and fastest optimization while retaining second-lowest LPIPS.

\paragraph{DAVIS.}
DAVIS provides no ground-truth novel views for these monocular videos, so we use it only qualitatively. On DAVIS~\citep{perazzi2016benchmark}, Mallard-Water contains non-rigid background ripples, while Drift-Turn and Motocross-Jump combine rapid camera motion and large object displacements; GaussTrace preserves their dynamic structures and boundaries more coherently than methods with fixed or independently estimated motion support.

\begin{table*}[t]
\caption{Complete-sequence cross-view comparison on NVIDIA ($\mathrm{camera}\ 0\!\rightarrow\!1$) and official-split comparison on iPhone DyCheck.}
\label{tab:nvidia-full-sequence-context}
\label{tab:iphone-mean}
\centering
\scriptsize
\setlength{\tabcolsep}{6pt}
\begin{tabular}{@{}lcccc|cccc@{}}
\toprule
\multirow{2}{*}{\textbf{Method}} & \multicolumn{4}{c}{\textbf{NVIDIA}} & \multicolumn{4}{c}{\textbf{iPhone DyCheck}} \\
\cmidrule(lr){2-5}\cmidrule(l){6-9}
& \textbf{PSNR} $\uparrow$ & \textbf{SSIM} $\uparrow$ & \textbf{LPIPS} $\downarrow$ & \textbf{Training Time} $\downarrow$
& \textbf{mPSNR} $\uparrow$ & \textbf{mSSIM} $\uparrow$ & \textbf{mLPIPS} $\downarrow$ & \textbf{Training Time} $\downarrow$ \\
\midrule
Gaussian Flow & 21.91 & 0.747 & 0.086 & \ranktwo{19\,min} & 16.44 & 0.601 & 0.321 & \ranktwo{23\,min} \\
Gaussian Marbles & \ranktwo{23.70} & \ranktwo{0.802} & \rankone{0.059} & 4\,h & 16.84 & 0.605 & 0.408 & 6\,h \\
MoSca & \rankthree{22.54} & \rankthree{0.766} & 0.084 & 1\,h & \ranktwo{19.44} & \ranktwo{0.716} & \rankone{0.254} & \rankthree{50\,min} \\
$\mathrm{SE}(3)$ B-SplineGS & 19.57 & 0.711 & 0.102 & \rankthree{30\,min} & 16.67 & 0.591 & 0.301 & \ranktwo{23\,min} \\
MotionScale & 22.43 & 0.731 & \rankthree{0.075} & 2\,h & \rankthree{18.34} & \rankthree{0.622} & \rankthree{0.275} & 2\,h \\
\textbf{Ours} & \rankone{23.91} & \rankone{0.821} & \ranktwo{0.070} & \rankone{4\,min} & \rankone{19.68} & \rankone{0.721} & \ranktwo{0.261} & \rankone{4\,min} \\
\bottomrule
\end{tabular}
\end{table*}

\subsection{Ablation Study}

\begin{wrapfigure}{r}{0.49\textwidth}
    \centering
    \includegraphics[width=\linewidth]{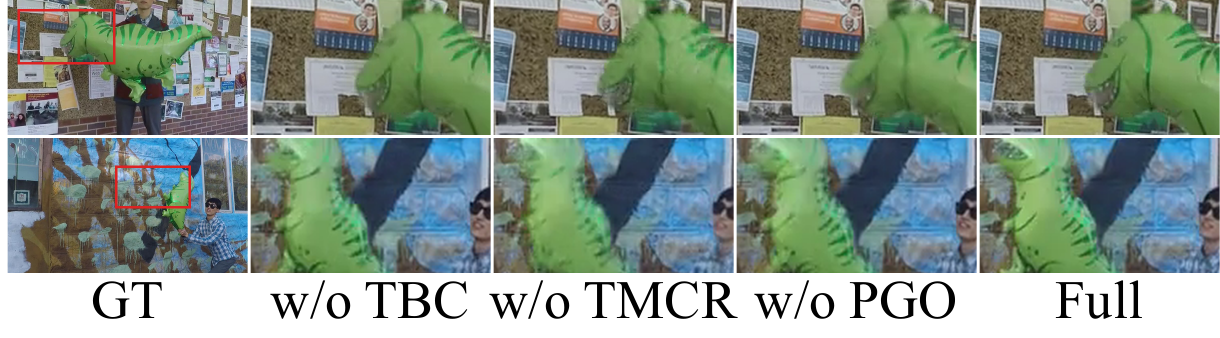}
    \caption{Qualitative ablations on Balloon1/2.}
    \label{fig:ablation-balloon1-roi}
\end{wrapfigure}

We ablate TBMM, MRTC, and PGO on NVIDIA Dynamic Scenes~\citep{yoon2020novel} under our fixed-camera complete-sequence evaluation; Table~\ref{tab:ablations} and Figure~\ref{fig:ablation-balloon1-roi} report the quantitative and qualitative results.

\begin{wraptable}{r}{0.49\textwidth}
\caption{Ablations on NVIDIA Dynamic Scenes; each configuration uses its HyperNeRF-selected $0.005$-dB budget.}
\label{tab:ablations}
\centering
\scriptsize
\setlength{\tabcolsep}{1.5pt}
\renewcommand{\arraystretch}{1.00}
\begin{tabular}{@{}>{\raggedright\arraybackslash}p{1.05in}cccc@{}}
\toprule
\shortstack{\textbf{Variant}\phantom{$\downarrow$}} &
\shortstack{\textbf{PSNR}$\uparrow$} &
\shortstack{\textbf{SSIM}$\uparrow$} &
\shortstack{\textbf{LPIPS}$\downarrow$} &
\shortstack{\textbf{Training}\\\textbf{Time} $\downarrow$} \\
\midrule
w/o TBG & 23.82 & \rankthree{0.813} & \ranktwo{0.072} & $5\,\mathrm{min}$ \\
w/o TBC & 17.24 & 0.598 & 0.248 & \rankone{4min}\\
w/o TMCR & 20.48 & 0.715 & 0.094 & \rankone{4min} \\
w/o MATC & \ranktwo{23.86} & \ranktwo{0.820} & \rankone{0.070} & 7min \\
w/o PGO & 21.39 & 0.749 & 0.088 & \rankone{4min} \\
Full & \rankone{23.91} & \rankone{0.821} & \rankone{0.070} & \rankone{4min} \\
\bottomrule
\end{tabular}
\end{wraptable}

\paragraph{The effect of TBMM.}
We ablate trajectory-basis grouping (TBG) and correction (TBC). Without TBG, each of the $516$ bases receives its own shared translation correction instead of the $32$-group correction. TBG preserves comparable visual quality (Table~\ref{tab:ablations}; Figure~\ref{fig:ablation-balloon1-roi}) while making the shared decoder $16.1\times$ narrower; this lowers its mixing, gradient-reduction, and coefficient-buffer cost, although rasterization and dense local residuals remain the dominant end-to-end workload. Removing TBC degrades reconstruction quality and motion alignment, confirming the need for learnable correction beyond frozen feed-forward trajectories.

\paragraph{The effect of MRTC.}
We ablate MRTC's tri-state motion-confidence routing (TMCR) and motion-aware temporal coreset (MATC). Replacing TMCR with binary static/dynamic routing degrades reconstruction (Table~\ref{tab:ablations}; Figure~\ref{fig:ablation-balloon1-roi}), showing that the transitional state preserves uncertain motion at ambiguous dynamic boundaries. For the reported long-sequence NVS evaluation, full-frame optimization reaches the same HyperNeRF-selected $0.005$~dB convergence criterion only with a $4{,}000$/$5{,}000$ schedule, raising training time from $4$ to $7$ minutes; MATC thus removes temporal redundancy empirically without material held-out quality loss.

\paragraph{The effect of PGO.}
Replacing PGO with one-stage joint updates of Gaussian attributes, cameras, and static, group-wise, and point-wise trajectory corrections from the first iteration degrades results (Table~\ref{tab:ablations}; Figure~\ref{fig:ablation-balloon1-roi}), showing that stabilizing scene structure before motion refinement prevents camera and trajectory corrections from absorbing early geometry and appearance errors.

\section{Limitations}
\label{sec:limitations}

\paragraph{\normalfont\bfseries Observation coverage.}
GaussTrace reconstructs the visible 3D support from the input sequence, but does not synthesize geometry that is never observed.
Novel views that expose such regions can therefore contain holes or floating artifacts, as in other monocular dynamic reconstruction methods~\citep{liu2025modgs}.
When a surface is only temporarily occluded but has valid geometric and trajectory support in other frames, persistent trajectories can retain its temporal identity; they cannot, however, replace missing geometry or correspondence evidence.

\paragraph{\normalfont\bfseries Prior errors and boundaries.}
The motion routing and trajectory association are fixed after scene stabilization, so inaccurate initial depth, trajectories, or dynamic scores may leave blurred boundaries or restrict the time-varying correction of a misrouted Gaussian.
In particular, a truly moving Gaussian whose initial score falls below the static threshold is routed as static and receives only a time-invariant position offset, so it cannot recover time-varying motion and may retain trajectory error.
The shared trajectory correction and point-wise residual can improve local projection consistency, but cannot introduce unsupported geometry, new topology, or motion support after refinement begins.
Future work will investigate visibility-aware Gaussian pruning and boundary-specific motion-support updates to better handle these regions.

\paragraph{\normalfont\bfseries Perceptual quality.}
Although GaussTrace leads the reported PSNR, SSIM, and optimization-time comparisons, its LPIPS is not uniformly the best among the evaluated methods.
One possible contributor is the time-shared covariance, which favors stable geometry but limits per-frame shape adaptation and may reduce perceptual fidelity in regions with complex appearance changes.

\section{Conclusion}
\label{sec:conclusion}

GaussTrace is a framework built around persistent 3D trajectories that constructs an explicit dynamic Gaussian scene from a single feed-forward 4D prediction followed by short, constrained per-scene refinement.
TBMM makes its shared trajectory-basis correction branch compact while retaining local residual freedom; MRTC assigns motion freedom and selects representative times; and PGO stabilizes scene structure before joint refinement.
Together, these modules preserve long-range motion coherence, recover sharper dynamic boundaries and non-rigid details, and achieve strong reconstruction quality with only $2$--$4$ minutes of scene-specific optimization across NVIDIA Dynamic Scenes, iPhone DyCheck, and DAVIS.

\subsection*{AI use statement}

We used generative AI tools for language editing and code-assistance during development.
All authors reviewed the resulting text, code, experiments, and figures and take responsibility for the final manuscript and artifacts.

\subsection*{Ethics statement}

This work evaluates dynamic-scene reconstruction on the publicly available NVIDIA Dynamic Scenes, iPhone DyCheck, and DAVIS benchmarks.
We use these data only for research, collect no new human-subject data, and release no personally identifying information.

\subsection*{Reproducibility statement}

The main paper specifies the input prior, optimization schedule, loss weights, renderer, protocol-specific source/test views and frame sampling, per-scene metrics, and optimizer-only timing boundary.
OmniX is an ECCV work with publicly released code and pretrained weights; we use its released weights unchanged as the frozen input prior.
The accompanying reproducibility package contains \texttt{ICLR19403\_core\_code}, \texttt{ICLR19403\_Video.mp4}, and the single-file manuscript \texttt{main.pdf}.
The core-code artifact implements the paper-specific TBMM, MRTC, and PGO operations for method inspection, while \texttt{main.pdf} provides algorithmic details, experimental configurations, and additional quantitative and qualitative analyses.
The supplementary video presents novel-view synthesis across NVIDIA, iPhone, and DAVIS scenes, tri-state motion-score visualizations against masks, trajectory changes before and after refinement, and comparisons on challenging background-motion and large-displacement cases.
The core code is deliberately a method-level supplement rather than a runnable end-to-end release; \texttt{main.pdf} specifies the associated protocols and hyperparameters.

\bibliography{iclr2027_conference}
\bibliographystyle{iclr2027_conference}

\clearpage
\end{document}